\documentclass[10pt,twocolumn,letterpaper]{article}

\usepackage[pagenumbers]{cvpr} 

\usepackage{booktabs}
\usepackage{graphicx}

\newsavebox{\methodpanels}
\newlength{\scatterheight}
\usepackage{tabularx}
\usepackage{array}

\definecolor{cvprblue}{rgb}{0.21,0.49,0.74}
\usepackage[pagebackref,breaklinks,colorlinks,allcolors=cvprblue]{hyperref}

\def\confName{CVPR}
\def\confYear{2027}

\title{PAGen: Policy-Aware Agentic 3D Scene Generation for Embodied Navigation}

\author{
Jinpeng Xue$^{1,*}$ \quad
Yanqi Bao$^{2,*,\dagger}$ \quad
Jing Huo$^{1,\ddagger}$ \quad
Zhengqing Chen$^{2}$\\
Kai Chen$^{1}$ \quad
Jieqi Shi$^{1}$ \quad
Yang Gao$^{1}$\\[0.5em]
$^{1}$Nanjing University \quad
$^{2}$Horizon Robotics\\[0.3em]
{\tt\small huojing@nju.edu.cn}
}

\begin{document}
\maketitle

\begingroup
\renewcommand{\thefootnote}{\fnsymbol{footnote}}
\footnotetext[1]{Co-first authors.}
\footnotetext[2]{Project leader.}
\footnotetext[3]{Corresponding author.}
\endgroup

\begin{abstract}
Training embodied navigation policies requires diverse simulation environments, making agentic 3D scene generation a scalable source of training data. Existing methods primarily prioritize visual realism and physical plausibility, often overlooking scene navigability and training utility, resulting in scenes-data whose difficulty may be poorly matched to the current policy model and costly to regenerate. We propose \textbf{PAGen}, a policy-in-the-loop agentic 3D scene generation framework that leverages policy execution feedback to assess generated scenes-data and provide guidance to edit data following the navigation policy capabilities. Specifically, we introduce \textbf{Task-Difficulty-Aware Scene Planning}, which estimates the initial scene difficulty based on the policy model and translates the task description and estimated difficulty into a structured scene representation to guide scene generation. Then, \textbf{Execution-Grounded Diagnosis} is designed for comparing policy rollouts under standard and oracle-assisted settings, combining task outcomes, behavioral traces, and spatial evidence to identify informative scenes and derive editing requests. Based on these requests, \textbf{Constrained Scene Editing} implements constraint-compliant local modifications to generated scenes, enabling efficient iterative refinement without full-scene regeneration. Experiments on HM3D V1, HM3D V2, and HSSD demonstrate that PAGen improves downstream navigation policy performance over existing 3D scene generation methods while increasing data efficiency and reducing generation costs.Project page: \url{https://doublebeta25.github.io/PAGen/}.
\end{abstract}    
\section{Introduction}
\label{sec:intro}
\begin{figure}[t]
    \centering

    \sbox{\methodpanels}{%
        \begin{minipage}[b]{0.70\columnwidth}
            \centering
            \includegraphics[width=\linewidth]
                {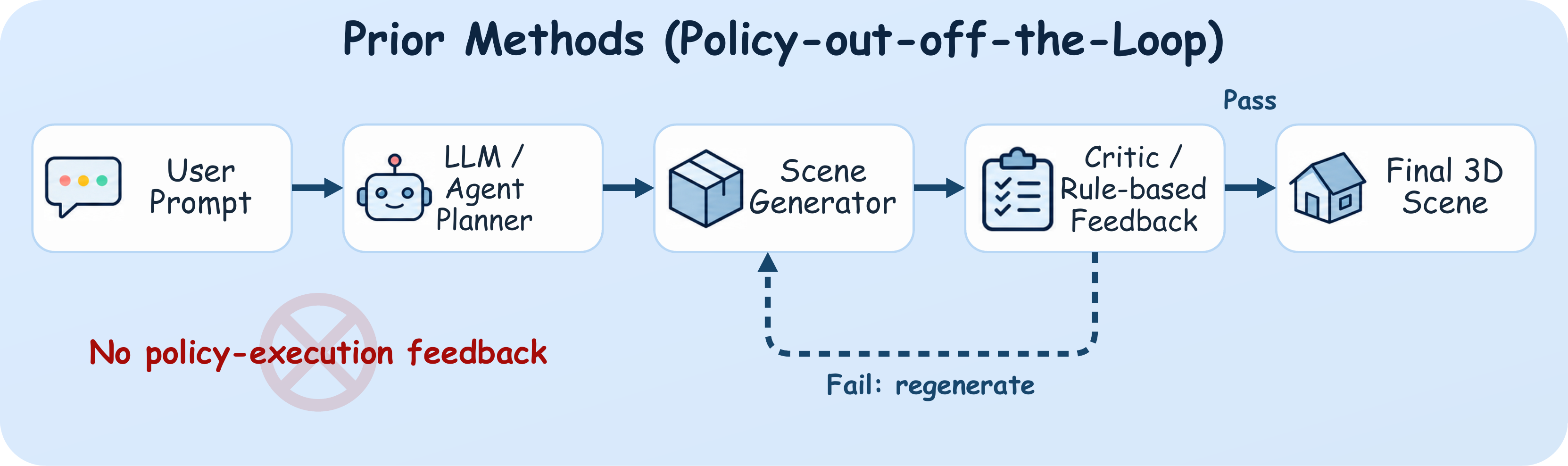}\par
            \nointerlineskip
            \parbox[c][12pt][c]{\linewidth}{%
                \centering\footnotesize
                (b) Prior methods
            }\par

            \vspace{4pt}

            \includegraphics[width=\linewidth]
                {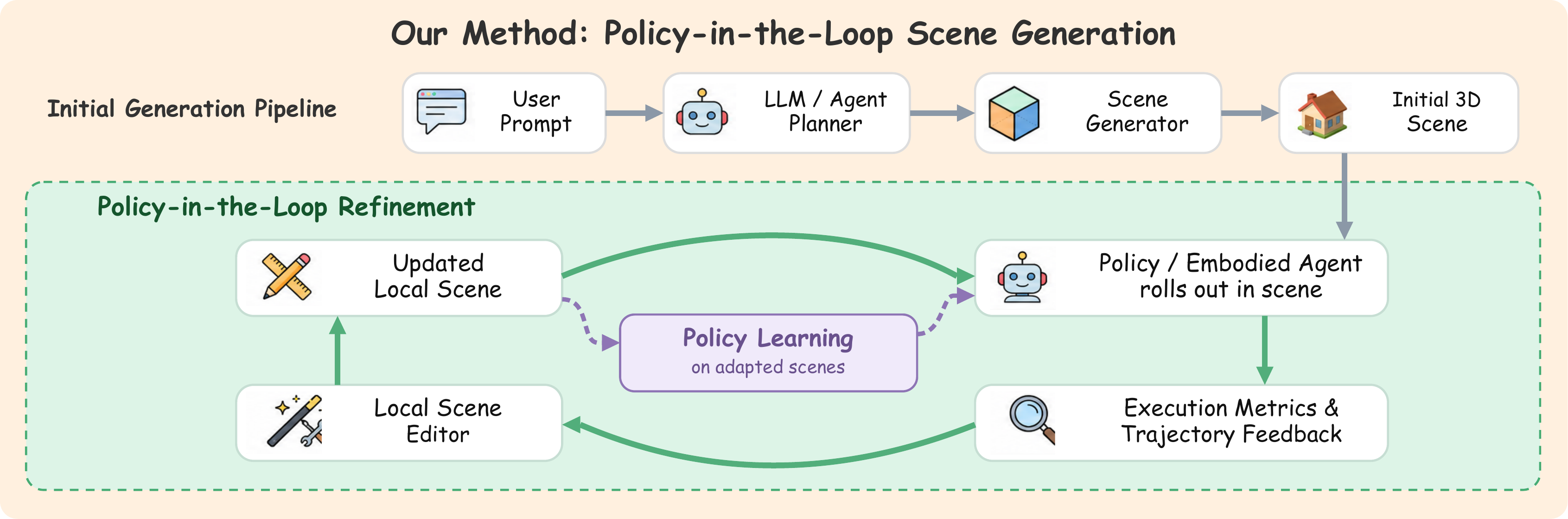}\par
            \nointerlineskip
            \parbox[c][12pt][c]{\linewidth}{%
                \centering\footnotesize
                (c) Our method
            }\par
        \end{minipage}%
    }

    \setlength{\scatterheight}{%
        \dimexpr\ht\methodpanels+\dp\methodpanels-22pt\relax
    }

    \begin{minipage}[b]{0.28\columnwidth}
        \centering
        \parbox[c][\scatterheight][c]{\linewidth}{%
            \centering
            \includegraphics[
                width=\linewidth,
                height=\scatterheight,
                keepaspectratio
            ]{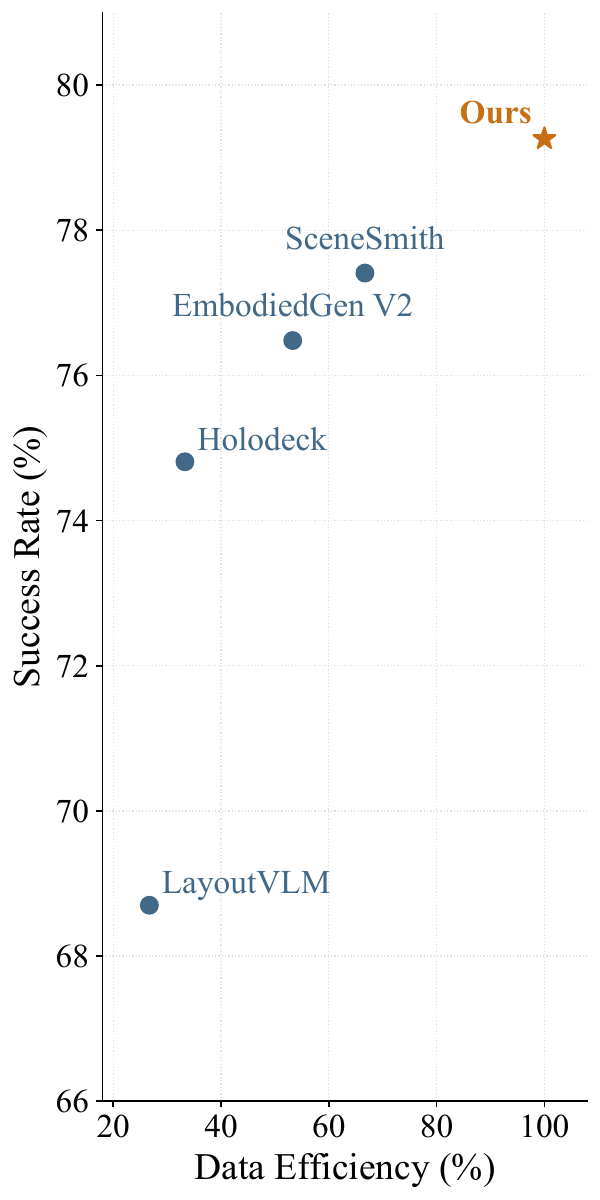}%
        }\par
        \nointerlineskip
        \parbox[c][22pt][c]{\linewidth}{%
            \centering\footnotesize
            (a) Method\\comparison
        }\par
    \end{minipage}%
    \hfill
    \usebox{\methodpanels}

    \caption{\textbf{Comparison with prior scene-generation methods.}
    (a) Downstream navigation success rate and data efficiency comparison, where data efficiency measured as the yield of navigation-usable training scenes. Prior methods may be unusable for navigation due to obstructed passages, inaccessible targets, or insufficient target visibility.
    (b) Prior methods refine scenes without policy-execution feedback.
    (c) Our method incorporates policy rollout feedback
    to guide local scene editing.}
    \label{fig:method_comparison}
\end{figure}

Navigation is a fundamental capability of embodied agents, supporting a wide range of applications in domestic assistance and service robotics~\cite{cheng2024navila,zhang2024uni}. Recent advances in vision-language models (VLMs) have extended navigation beyond geometric goal reaching to language-guided semantic object search and exploration in unseen environments~\cite{yokoyama2024vlfm,huang2023visual,zhang2024uni,cheng2024navila}. Enabling these capabilities to generalize across diverse environments requires large-scale and diverse training data covering variations in spatial layouts, object configurations, and task conditions~\cite{deitke2022️,ehsani2024spoc}. Given the high cost and labor involved in collecting such data in the real world, constructing diverse 3D simulation scenes provides a scalable solution for navigation data generation.

Traditional 3D scene synthesis approaches construct simulation environments through manual modeling, real-world reconstruction, and procedural generation~\cite{deitke2022️,raistrick2024infinigen,tang2024diffuscene}. Recent advances in large language models (LLMs) have enabled agentic approaches to automate this process through a closed-loop pipeline encompassing scene layout planning, asset synthesis, scene validation, and iterative refinement~\cite{yang2026sceneweaver,pfaff2026scenesmith,xia2026sage}. However, these methods primarily focus on the physical plausibility and visual realism of generated scenes, with limited consideration of their navigability by embodied agents and utility for downstream policy learning. This can result in a mismatch between scene difficulty and policy capabilities: overly simple scenes provide limited learning signals, whereas overly challenging scenes offer few opportunities for successful navigation and may destabilize policy training~\cite{parker2022evolving,liang2024environment}. Consequently, generating large volumes of such poorly matched scenes incurs substantial computational overhead while offering limited improvements in policy performance.

To address these limitations, we propose \textbf{PAGen}, a \textbf{P}olicy-in-the-loop \textbf{A}gentic 3D Scene \textbf{Gen}eration framework that integrates navigation policy feedback into simulation scene generation and adaptation, in Fig.~\ref{fig:method_comparison}(c). By evaluating policy interactions with generated scenes, PAGen assesses their navigability and training utility, guiding the selection of informative environments and constraint-compliant local edits that align scene difficulty with current policy capabilities while preserving task requirements and physical validity. These local edits avoid costly full-scene regeneration, while the resulting environments support subsequent policy updates whose execution feedback guides further scene adaptation, enabling iterative co-evolution between navigation policies and scene generation.

Specifically, PAGen comprises three components: \textbf{Task-Difficulty-Aware Scene Planning}, \textbf{Execution-Grounded Diagnosis}, and \textbf{Constrained Scene Editing}. Given a natural-language navigation task, \textbf{Task-Difficulty-Aware Scene Planning} first estimates an initial difficulty  for the task. It then translates the task description and estimated difficulty into a structured scene graph that captures task semantics, spatial relations, and scene-complexity constraints, providing guidance for initial scene generation. Based on the initially generated scenes, \textbf{Execution-Grounded Diagnosis} evaluates navigation policy performance through paired rollouts under standard and oracle-assisted settings, where the latter provides additional scene-derived cues beyond the agent's ordinary observations. By comparing task outcomes and behavioral traces across the two settings, together with spatial evidence from the scenes, it assesses the training utility of each scene, determines whether it should be retained or refined, and derives evidence-grounded editing requests. In contrast to existing policy-out-of-the-loop approaches that rely on repeated full-scene regeneration, \textbf{Constrained Scene Editing} applies diagnosis-derived feedback to make targeted, constraint-compliant modifications to selected objects or regions within the existing scene, preserving task requirements and protected scene elements while enabling iterative refinement.

Integrating these components, PAGen establishes an efficient policy-in-the-loop framework for 3D scene generation and adaptation. Experiments demonstrate that policies trained on PAGen-generated scenes outperform those trained on scenes produced by existing 3D scene generation methods. PAGen also improves data efficiency (100\% yield of navigation-usable training scenes, as shown in Fig.~\ref{fig:method_comparison}(a)) by generating a higher proportion of navigable and training-usable scenes, while targeted local editing further reduces scene generation costs. Qualitative results also show that PAGen produces task-consistent and navigable scenes, mitigating issues such as obstructed routes and inaccessible goals. Ablation studies validate the contributions of individual components, while efficiency comparisons highlight the advantages of local editing over full-scene regeneration. Furthermore, PAGen enables co-evolution of navigation policies and training scenes-data, allowing policies to progressively improve through successive training rounds while guiding further scene refinement. The main contributions are summarized as follows:

\begin{itemize}
    \item We propose PAGen, a policy-in-the-loop agentic 3D scene generation framework that leverages navigation policy feedback to efficiently adapt scene difficulty and generate informative training environments, enabling iterative co-evolution between training scenes and policies.

    \item We develop three complementary components: Task-Difficulty-Aware Scene Planning for initial scene construction, Execution-Grounded Diagnosis for policy-driven scene validation, and Constrained Scene Editing for efficient, feedback-guided local scene refinement.

    \item Experiments demonstrate that policies trained on PAGen-generated scenes outperform those trained on scenes from existing 3D scene generation methods. PAGen further improves data efficiency by increasing the proportion of navigable and training-useful scenes, while targeted local editing reduces scene generation costs.
\end{itemize}

\section{Related Work}
\label{sec:formatting}
\textbf{Indoor 3D Scene Generation.} Indoor scene generation spans data-driven, procedural, and foundation-model-guided approaches. Data-driven methods such as DiffuScene~\cite{tang2024diffuscene} learn distributions of object attributes and spatial arrangements from existing datasets. Procedural systems such as ProcTHOR~\cite{deitke2022️} and Infinigen~\cite{raistrick2024infinigen} Indoors construct diverse environments through procedural rules and constraints. Language-guided and vision-language-guided methods introduce
natural-language control over scene composition and layout. LayoutGPT uses language models for layout planning, while Holodeck combines language-guided asset selection with spatial constraints~\cite{feng2023layoutgpt,yang2024holodeck}. LayoutVLM integrates vision-language reasoning with differentiable layout optimization~\cite{sun2025layoutvlm}. Agentic systems such as SceneWeaver~\cite{yang2026sceneweaver}, SceneSmith~\cite{pfaff2026scenesmith}, and EmbodiedGen V2~\cite{wang2026embodiedgen} coordinate generation stages through tool use, evaluation, and iterative refinement. Task-oriented scene generation incorporates functional specifications and embodied task requirements into environment construction. Function2Scene conditions indoor layouts on functional specifications, MesaTask addresses task-driven tabletop scene generation, and SAGE integrates embodied task intent into scene synthesis ~\cite{wang2026function2scene,hao2026mesatask,xia2026sage}. Moving beyond task-conditioned construction, EmbodiedSmith integrates task execution into the generation process and uses execution feedback to refine scenes and tasks for demonstration generation ~\cite{qin2026embodiedsmith}. Building on these advances, PAGen combines task and difficulty
constraints with policy execution feedback to select and
locally refine scenes for training the current navigation policy.

\noindent\textbf{Embodied Navigation.}
Object-goal navigation requires an agent to locate an instance
of a specified object category and stop near it in an unfamiliar
environment~\cite{chaplot2020object,yokoyama2024vlfm}.
SemExp combines semantic mapping with goal-oriented exploration,
while PEANUT predicts unseen target locations to guide
search~\cite{chaplot2020object,zhai2023peanut}.
Zero-shot methods such as VLFM use pretrained vision-language
models to guide exploration toward target-relevant
regions~\cite{yokoyama2024vlfm}.
Recent vision-language-action models integrate perception,
language, and action prediction: Uni-NaVid unifies multiple
navigation tasks through video observations, while NaVILA
couples language-conditioned navigation with low-level
locomotion~\cite{zhang2024uni,cheng2024navila}.
LongNav-R1 and VLingNav further incorporate online reinforcement
learning to improve navigation through environment
interaction~\cite{wang2026vlingnav,hu2026longnav}.
ProcTHOR and Holodeck complement these policy advances by generating
diverse training environments to improve navigation
generalization~\cite{deitke2022️,yang2024holodeck}.
PAGen uses paired standard and oracle-assisted rollouts to assess
scene utility and guide scene selection and refinement for  policy learning.

\noindent\textbf{Adaptive Environment Generation and Co-Evolution.} Adapting training environments to agent capabilities has been studied in open-ended learning and unsupervised environment design~\cite{wang2019paired,parker2022evolving}. POET co-evolves environment--agent pairs with cross-environment
policy transfer~\cite{wang2019paired}, while ACCEL combines
evolutionary environment editing with regret-based prioritization
to construct adaptive curricula at the frontier of the learner's
capabilities~\cite{parker2022evolving}. LLM-based methods extend adaptive generation to environment
configurations and executable programs.
EnvGen adapts environment configurations based on agent performance
to target underdeveloped skills, while Eurekaverse evolves terrain
programs using policy feedback for locomotion
training~\cite{zala2024envgen,liang2024environment}. Recent work integrates generative simulation with downstream
policy learning.
MetaGenSim uses meta-learning to estimate data utility from
downstream validation performance and guide simulation parameter
selection and task-targeted data generation~\cite{ma2026active}.
SimWorld Studio couples an evolving coding agent with embodied
policy learning, using policy performance feedback to generate
adaptive environment curricula~\cite{kang2026simworld}. EmbodiedSmith also couples scene and task refinement through
task execution feedback~\cite{qin2026embodiedsmith}.
Building on execution-guided environment adaptation, PAGen
focuses on task-conditioned indoor scenes for navigation policy
training.
It combines paired policy evaluation with execution-grounded
local editing to adjust scene difficulty while preserving task
requirements, protected scene elements, and task reachability.
Scene refinement uses a fixed policy, while retained scenes
support policy updates across rounds.
\section{Method}
\label{sec:method}

\begin{figure*}[t]
    \centering
    \includegraphics[width=0.9\textwidth]{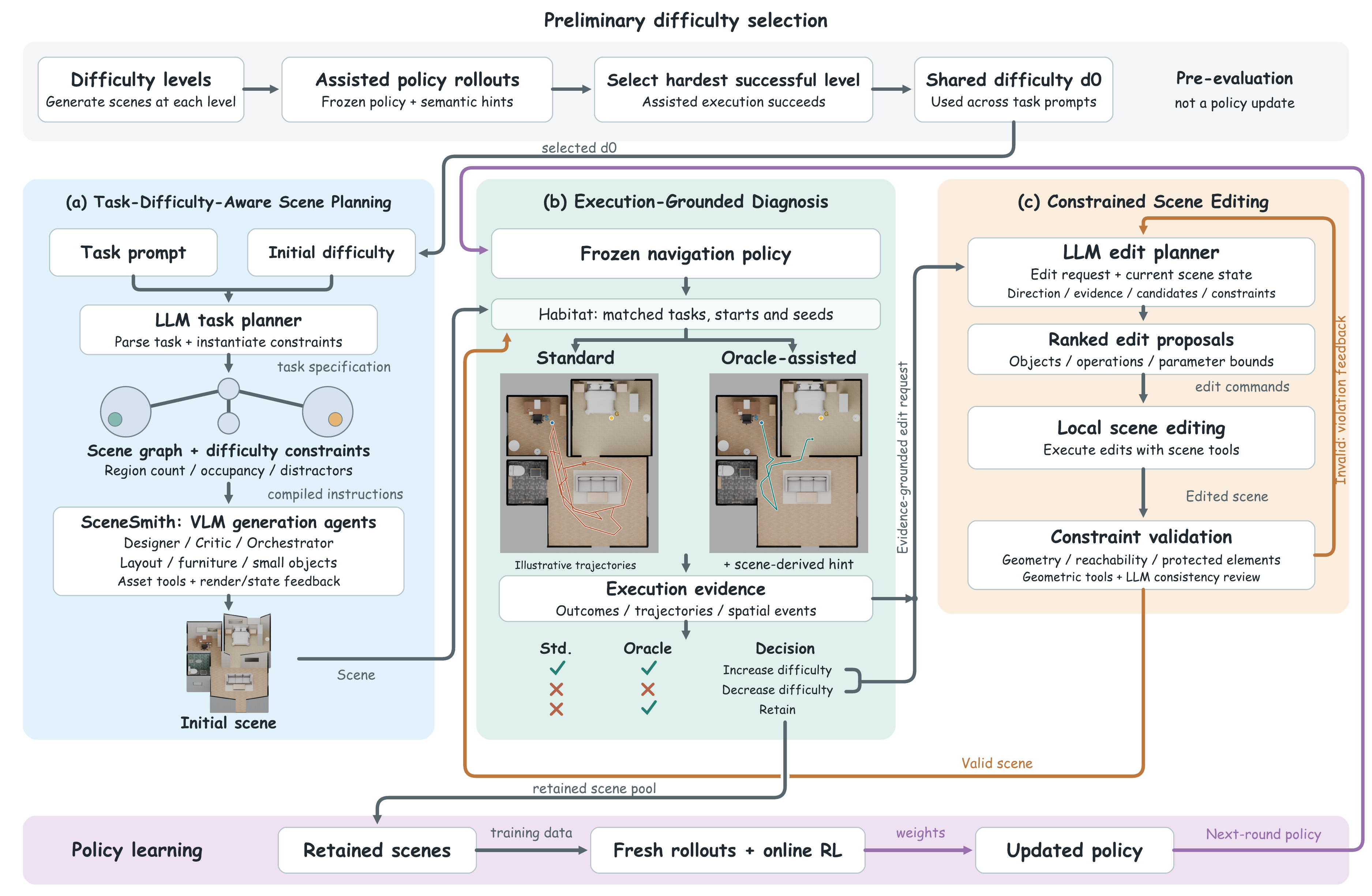}
    \caption{
        \textbf{Overview of PAGen.}
        (a) The task prompt and initial difficulty condition a
        scene graph that guides constrained scene generation.
        (b) Paired rollouts under standard and oracle-assisted
        conditions provide evidence for difficulty adjustment
        or scene retention.
        (c) Bounded local edits undergo constraint checks:
        invalid candidates trigger editing retries, while valid
        candidates return to paired policy evaluation.
        Retained scenes support policy updates for the next round.
        Checkmarks and crosses denote success and failure,
        respectively.
    }
    \label{fig:pipeline}
\end{figure*}

PAGen generates task-conditioned indoor scenes and uses navigation
policy execution feedback to guide scene selection and local
refinement for subsequent policy training. We use a shared initial difficulty level, selected through a
separate preliminary evaluation of the navigation policy, to
configure initial scene generation across all input prompts.
As illustrated in Fig.~\ref{fig:pipeline}, PAGen integrates
three components.
Task-Difficulty-Aware Scene Planning combines navigation
requirements from the input prompt with a shared initial
difficulty level in a scene graph for stage-wise generation.
This difficulty level is selected through a separate
preliminary policy evaluation.
Execution-Grounded Diagnosis uses paired standard and
oracle-assisted rollouts under a fixed policy to guide
scene retention and refinement, deriving editing requests
from execution outcomes, behavioral traces, and spatial evidence.
Constrained Scene Editing applies targeted local modifications
while preserving task requirements and protected scene elements.
Validation and paired re-evaluation determine whether candidates
are retained, further refined, or discarded.
Retained scenes support policy training, and the updated policy
guides scene refinement in the next round.

\subsection{ Task-Difficulty-Aware Scene Planning}
\label{sec:translation}
\noindent\textbf{Task- and difficulty-conditioned scene graph.}
Given a natural-language prompt $p$, we use the specified target
category when available; otherwise, we randomly sample one from
a predefined category bank $\mathcal{O}$.
An LLM completes the task configuration $\mathcal{T}$
by specifying appropriate start and goal regions and relevant
spatial relations, while respecting the requirements provided
in $p$.
We combine this semantic configuration with the constraints
$\mathcal{C}_{d_0}$ associated with the selected initial difficulty
level $d_0$ to construct a scene graph:
\begin{equation}
    G = (V,E,\mathcal{C}_{d_0}).
    \label{eq:semantic_scene_graph}
\end{equation}
The nodes $V$ represent rooms, the target object, and any reference
entities used to specify the starting location.
The edges $E$ encode containment, room connectivity, and
the specified spatial relations.

The constraints $\mathcal{C}_{d_0}$ specify admissible ranges for the number
of regions traversed along the start--goal route, furniture occupancy
within individual rooms and local start/target regions, and non-target
distractor counts across the scene and within the target room.

\noindent\textbf{Stage-wise generation and constraint validation.}
We compile the scene graph $G$ into instructions for layout
construction, furniture arrangement, and small-object placement
to progressively construct the initial scene $S_0$.
At the layout and final-scene stages, we construct an instance
mapping $\mathcal{B}$ that links semantic entities in $G$ to
concrete rooms and objects.
Using these bindings and the generated scene state, we check
required entity bindings and room connectivity, and measure
region counts, furniture occupancy, and non-target distractor
counts against the specified constraints.
Violations of hard requirements trigger corrective generation;
scenes with unresolved hard violations are not admitted to
policy evaluation.
The instance mapping also identifies task-critical scene
elements that must be preserved during subsequent editing.

\subsection{Execution-Grounded Diagnosis}
\label{sec:diagnosis}

\noindent\textbf{Paired Execution And Scene Assessment.}
Starting from the generated scene $S_0$, we use policy execution
to assess candidate scenes and guide their refinement.
Within each training round, the current navigation policy $\pi$
is held fixed across scene refinement iterations.
At iteration $j$, it is evaluated in scene $S_j$ under standard
and oracle-assisted conditions.
The two evaluations share the same task instances, initial states,
goals, and random seeds:
\begin{equation}
\begin{aligned}
\mathcal{R}_j^{0}
    &= \operatorname{Evaluate}(\pi, S_j, \mathcal{Q}, \varnothing), \\
\mathcal{R}_j^{+}
    &= \operatorname{Evaluate}(\pi, S_j, \mathcal{Q}, h_j).
\end{aligned}
\label{eq:paired_execution}
\end{equation}
Here, $\mathcal{Q}$ denotes the fixed evaluation set of task
instances and random seeds.
The input $h_j$ provides scene-derived auxiliary semantic
information, whereas $\varnothing$ denotes its absence.
The execution records $\mathcal{R}_j^{0}$ and $\mathcal{R}_j^{+}$
contain task outcomes, behavioral trajectories, and associated
events under the two conditions, respectively.

Under the standard condition, the policy navigates using visual
observations and the target category.
The oracle-assisted condition augments the task prompt with
a semantic location hint derived from ground-truth scene
bindings and geometry, specifying the target room and,
when available, a nearby furniture reference.

Furniture references are selected within the target room using
predefined keywords, requiring a horizontal extent of at least
0.4\,m along either axis and a height of at least 0.3\,m.
We select the eligible reference with the smallest horizontal
bounding-box gap to the target, breaking ties by horizontal center
distance.
The hint includes this reference only if the gap is at most 1.5\,m;
otherwise, it specifies only the target room.
The two evaluation conditions differ only in the availability
of the semantic hint, with all others  held fixed.

The paired execution outcomes determine the scene refinement
direction.
Scenes in which the policy fails under the standard condition
but succeeds with semantic guidance are retained as potentially
valuable training candidates, as they expose tasks that the current
policy can complete with additional location information.
Success under both conditions triggers difficulty-increasing
refinement to introduce further navigation challenges.
Failure under both conditions triggers difficulty-reducing
refinement, with the execution records examined to identify
candidate edit locations.
To obtain a scene-level decision $d_j$, we pool paired outcomes
across task instances and random seeds and select the most
frequent outcome category.
A fixed priority order---retain, increase difficulty,
then decrease difficulty---resolves ties.

\noindent\textbf{Evidence-grounded Edit Requests.}
For scenes requiring refinement, the direction determined by
paired evaluation guides the analysis of execution trajectories
and events to identify candidate objects and regions for editing.
These candidates and their supporting evidence are passed to
the editing planner in Sec.~\ref{sec:scene_editing}, which selects
the specific edit targets, operations, and parameters.

For difficulty reduction, we examine failed executions under
the oracle-assisted condition.
When a failed trajectory can be linked to a specific scene
object, the object and associated events provide evidence for
candidate edits.
Additional candidates are identified by their proximity to the
failed trajectory, restricted to editable objects within the
same room.
For difficulty increase, we examine successful trajectories
under the standard condition and extract segments exhibiting
forward progress.
Spatially adjacent segments within the same room are grouped
to identify local regions that the current policy navigates
successfully.
Nearby editable objects and regions where object insertion is
permitted are then associated with these segments, yielding
candidate edit locations for introducing additional navigation
challenges.

We consolidate the execution evidence and candidate edit targets
with the refinement direction and editing constraints into a
structured edit request:
\begin{equation}
    \mathcal{E}_j =
    (d_j, \mathcal{Z}_j, \Omega_j, \mathcal{A}_j, \mathcal{P}_j),
    \label{eq:edit_request}
\end{equation}
where $d_j$ denotes the refinement direction,
$\mathcal{Z}_j$ contains the selected execution evidence,
and $\Omega_j$ specifies the candidate objects and regions.
The permitted editing operations are defined by $\mathcal{A}_j$,
while $\mathcal{P}_j$ specifies the task requirements to be
preserved and the protected scene elements that must remain
unchanged.

\begin{table*}[!t]
    \centering
    \caption{
        Data efficiency and downstream navigation performance of different scene-generation methods. Data efficiency is evaluated on 30 generation cases. Policy performance is measured after \textbf{one training round} on 540 evaluation episodes across HM3D V1, HM3D V2, and HSSD. Data efficiency and SR are reported in percentages; ADL is measured in meters. Best results are  bold.
    }
    \label{tab:training_utility}

    \footnotesize
    \setlength{\tabcolsep}{4pt}
    \renewcommand{\arraystretch}{1.08}

    \begin{tabular*}{\textwidth}{
        @{\extracolsep{\fill}}lc*{8}{c}@{}
    }
        \toprule
        &
        & \multicolumn{2}{c}{HM3D V1}
        & \multicolumn{2}{c}{HM3D V2}
        & \multicolumn{2}{c}{HSSD}
        & \multicolumn{2}{c}{Overall} \\
        \cmidrule(lr){3-4}
        \cmidrule(lr){5-6}
        \cmidrule(lr){7-8}
        \cmidrule(lr){9-10}

        Scene source
        & Data Efficiency$\uparrow$
        & SR$\uparrow$ & ADL$\downarrow$
        & SR$\uparrow$ & ADL$\downarrow$
        & SR$\uparrow$ & ADL$\downarrow$
        & SR$\uparrow$ & ADL$\downarrow$ \\
        \midrule

        Holodeck
        & 33.3
        & 68.89 & 3.155
        & 80.00 & 1.406
        & 75.56 & 2.178
        & 74.81 & 2.246 \\

        LayoutVLM
        & 26.7
        & 62.22 & 3.840
        & 73.89 & 1.755
        & 70.00 & 2.770
        & 68.70 & 2.788 \\

        EmbodiedGen V2
        & 53.3
        & 70.56 & 2.858
        & 79.44 & 1.547
        & 79.44 & 2.141
        & 76.48 & 2.182 \\

        SceneSmith
        & 66.7
        & 71.11 & 2.788
        & 81.11 & 1.379
        & 78.33 & 1.910
        & 76.85 & 2.026 \\

        \midrule
        Ours
        & \textbf{100.0}
        & \textbf{71.67} & \textbf{2.767}
        & \textbf{84.44} & \textbf{1.266}
        & \textbf{82.78} & \textbf{1.756}
        & \textbf{79.63} & \textbf{1.930} \\
        \bottomrule
    \end{tabular*}
\end{table*}

\subsection{Constrained Scene Editing}
\label{sec:scene_editing}
\noindent\textbf{Editing Proposal Generation.}
Given an editing request $\mathcal{E}_j$ and the current scene $S_j$, we use a large language model to generate a set of structured local editing proposals:
\begin{equation}
    \mathcal{H}_j
    = \operatorname{Plan}(S_j, \mathcal{E}_j)
    = \left\{
        \Delta_j^{(1)}, \ldots, \Delta_j^{(M)}
      \right\},
    \label{eq:editing_proposals}
\end{equation}
where $M$ denotes the number of proposals.
Each proposal specifies edit targets, operation types, and parameter
ranges, together with supporting execution evidence and expected
behavioral effects.
The LLM selects rooms, objects, and operations by jointly considering
execution traces, object geometry, spatial arrangements, and support
relations.
Difficulty-reducing proposals aim to improve clearance, target
visibility, or search conditions.
Difficulty-increasing proposals modify geometry, occlusion, or
passages in successfully navigated regions while preserving task
feasibility.
When multiple objects are involved, their edits are coordinated.

The LLM prioritizes proposals based on their grounding in
execution evidence and anticipated effectiveness in achieving
the desired difficulty adjustment.
For proposals with comparable expected effects, modification
scope and estimated implementation cost serve as secondary
ranking criteria.
Proposals are then validated and executed in the resulting order.

\noindent\textbf{Constrained Scene Editing and Validation.}
Following the proposed order, we check each editing proposal for compliance with the editing constraints. These pre-edit checks verify that the selected objects and regions fall within the authorized scope, that operation types and parameters are admissible, and  that the proposed changes
respect protected targets and task relations. Proposals that fail these checks are skipped, and their violations are recorded.

Each valid proposal is executed on an independent copy of the current scene $S_j$, yielding a candidate scene:
\begin{equation}
    \widetilde{S}_j^{(m)}
    = \operatorname{Edit}\!\left(
        S_j, \Delta_j^{(m)}
      \right),
    \label{eq:candidate_scene_construction}
\end{equation}
where $\Delta_j^{(m)}$ denotes the $m$-th editing proposal and $\widetilde{S}_j^{(m)}$ its resulting scene. Constrained editing tools instantiate the proposed operations within their specified parameter bounds. Edits are restricted to the selected objects and regions,
reusing the existing scene outside the editing scope. For proposals involving multiple operations, we execute them in the prescribed sequence and validate the resulting candidate.

Candidate scenes are jointly validated for state consistency, physical validity, and task reachability. We compare scene states and exported geometry before and after editing to verify that object additions, removals, pose changes, and the extent of modifications conform to the editing proposal. These checks also ensure that the target object and scene elements outside the authorized editing scope remain unchanged. Physical validation relies on Drake’s collision geometry queries to detect object interpenetration. An LLM additionally reviews the scene state and validation
results for consistency with the affected objects' intended
functions and the editing plan. To preserve task execution conditions, a navigation mesh is constructed for each candidate scene using the specified robot dimensions. Validation checks path connectivity from the fixed starting positions to target observation poses, together with target visibility at these poses.

Candidates satisfying the validation criteria undergo paired
policy re-evaluation under standard and oracle-assisted
conditions to assess the effects of local edits on navigation
performance, with the policy, task instances, and random seeds fixed. The outcomes determine whether the candidate is retained or further refined according to the decision rules in Sec.~\ref{sec:diagnosis}. If a candidate fails scene validation, the current scene remains unchanged and the remaining proposals are attempted in the prescribed order. If no proposal yields a valid candidate, the accumulated validation feedback guides a new round of editing proposal generation.

\begin{table}[t]
    \centering
    \caption{
        Navigation performance across successive rounds of policy-guided scene generation and training. Best results are highlighted in bold.
    }
    \label{tab:policy_versions}

    \small
    \setlength{\tabcolsep}{12pt}
    \renewcommand{\arraystretch}{1.15}

    \begin{tabular}{lcc}
        \toprule
        Policy version & SPL$\uparrow$ & SoftSPL$\uparrow$ \\
        \midrule
        V1 & 0.3880 & 0.3996 \\
        V2 & 0.3963 & 0.4155 \\
        V3 & \textbf{0.4122} & \textbf{0.4311} \\
        \bottomrule
    \end{tabular}
\end{table}

\subsection{Scene--Policy Collaborative Iteration}
\label{sec:collaborative_iteration}

PAGen alternates between scene refinement and navigation policy
optimization.
At training round $t$, the current policy $\pi_t$ is held fixed
during scene diagnosis and editing.
Here, $\pi_t$ denotes the policy used as $\pi$ in
Sec.~\ref{sec:diagnosis} during round $t$.
For each scene, the task instances, initial states, goals, and
evaluation seeds remain unchanged across refinement iterations.
Valid candidates requiring further refinement become the starting
points for subsequent iterations, with updated execution records
guiding the refinement direction and local editing requests.

Scenes selected for retention are collected into a training-scene
pool and used for subsequent policy optimization, yielding an
updated policy $\pi_{t+1}$.
The updated policy is then used for scene diagnosis and refinement
in the next round.
Paired execution outcomes are reassessed under $\pi_{t+1}$ to
determine scene retention and editing directions as policy
capabilities change.
\section{Experiments}
\label{sec:experiments}
\subsection{Training Utility of Generated Scenes}
\label{traning_utility}
\noindent\textbf{Setup.}

We compare our method with Holodeck, LayoutVLM,
EmbodiedGen~V2, and SceneSmith using the same prompts.
We measure data efficiency over 30 input cases as the
fraction yielding a scene that satisfies the specified
navigation task requirements after each method's complete
generation and refinement procedure.
All input cases, including unsuccessful ones, remain
in the denominator. Consistent with the ObjectNav episode
validity criteria in HM3DSEM~\cite{yadav2023habitat},
we require a navigable start location and a reachable
goal object. We additionally check task-specific semantic,
spatial, and difficulty constraints.
A scene is counted as valid only if all applicable
requirements are satisfied.

\begin{table*}[!t]
    \centering
    \vspace{-5mm}
    \caption{
        Ablations of scene planning and execution-grounded diagnosis.
        Both-success and Both-failure denote success and failure,
        respectively, under both evaluation conditions; the full method retains standard-failure/assisted-success scenes.
        SR is reported in percentages and ADL in meters.
        Best results are bold, including ties.
}
    \label{tab:ablation}

    \footnotesize
    \setlength{\tabcolsep}{4pt}
    \renewcommand{\arraystretch}{1.08}

    \begin{tabular*}{\textwidth}{
        @{\extracolsep{\fill}}l*{8}{c}@{}
    }
        \toprule
        & \multicolumn{2}{c}{HM3D V1}
        & \multicolumn{2}{c}{HM3D V2}
        & \multicolumn{2}{c}{HSSD}
        & \multicolumn{2}{c}{Overall} \\
        \cmidrule(lr){2-3}
        \cmidrule(lr){4-5}
        \cmidrule(lr){6-7}
        \cmidrule(lr){8-9}

        Configuration
        & SR$\uparrow$ & ADL$\downarrow$
        & SR$\uparrow$ & ADL$\downarrow$
        & SR$\uparrow$ & ADL$\downarrow$
        & SR$\uparrow$ & ADL$\downarrow$ \\
        \midrule

        \multicolumn{9}{c}{\textit{Task-Difficulty-Aware Scene Planning}} \\
        w/o Task-Difficulty-Aware Scene Planning
        & 69.44 & \textbf{2.726}
        & 83.33 & 1.304
        & 81.67 & 1.791
        & 78.15 & 1.940 \\
        \midrule

        \multicolumn{9}{c}{\textit{Execution-Grounded Diagnosis}} \\
        Both-success(Oracle-assisted)
        & 65.56 & 3.027
        & 72.78 & 2.056
        & 72.22 & 2.611
        & 70.19 & 2.565 \\

        Both-failure(Oracle-assisted)
        & 71.11 & 3.010
        & 78.33 & 1.633
        & 76.67 & 2.222
        & 75.37 & 2.288 \\
        \midrule

        Full method
        & \textbf{71.67} & 2.767
        & \textbf{84.44} & \textbf{1.266}
        & \textbf{82.78} & \textbf{1.756}
        & \textbf{79.63} & \textbf{1.930} \\
        \bottomrule
    
    \end{tabular*}

\end{table*}

For downstream training, all methods use LongNav-R1
initialized from the same released RL checkpoint,
with identical HAPO hyperparameters.
Each method combines 24 generated scenes with eight
HM3D scenes from the original training set for replay.
For Table~\ref{tab:training_utility}, all policies
undergo one training round comprising 256 trajectories
(192 from generated scenes and 64 from HM3D)
and 128 optimizer updates.
No auxiliary information or teacher actions are
provided during training.

We evaluate all policies on the same 540 episodes,
with 180 each from HM3D V1, HM3D V2, and HSSD.
Episodes allow at most 500 actions and succeed when
the policy issues a stop action at a geodesic distance
of less than 1\,m from the target.
We report success rate (SR) and average final distance
to the target (ADL, in meters).
Full-set evaluation results are provided in
Appendix.

We further evaluate three rounds of policy-guided
scene generation and training.
V1 denotes the policy after the first round.
In each subsequent round, the preceding policy guides
scene generation and refinement through execution
feedback and is then further trained on the resulting
scenes, yielding V2 and V3.
Each round uses the same training budget and HM3D
replay proportion.
Table~\ref{tab:policy_versions} reports SPL and SoftSPL
on the same 540 evaluation episodes.

\noindent\textbf{Results.}

Table~\ref{tab:training_utility} shows that PAGen achieves
100.0\% data efficiency (30/30), compared with 66.7\% (20/30)
for SceneSmith, the strongest baseline.
After one training round, our scenes yield the highest overall
SR of 79.63\%, exceeding SceneSmith by 2.78 percentage points,
and the lowest overall ADL of 1.930\,m versus 2.026\,m.
PAGen also achieves the highest SR and lowest ADL on each evaluation dataset, supporting its utility for downstream navigation training. 
As shown in Table~\ref{tab:policy_versions}, SPL increases
from 0.3880 to 0.4122 and SoftSPL from 0.3996 to 0.4311
across three rounds. These gains support the co-evolution
of scenes and navigation policies: policy feedback guides
scene adaptation, and the resulting scenes support
further policy improvement.
To further validate our conclusions, we conduct additional
experiments with other navigation policy models.
The results are provided in the appendix.
\subsection{Task Executability of Generated Scenes}
\label{Executability}

\begin{table}[t]
    \centering
    \caption{
        Token consumption for scene generation.
        M denotes millions of tokens.
    }
    \label{tab:editing_efficiency}

    \small
    \renewcommand{\arraystretch}{1.15}
    \begin{tabularx}{\columnwidth}{
        @{}>{\raggedright\arraybackslash}X r@{}
    }
        \toprule
        Configuration & Total tokens (M)$\downarrow$ \\
        \midrule
        SceneSmith  & 153.10 \\
        Regeneration from scratch  & 146.08 \\
        Full method & \textbf{15.65} \\
        \bottomrule
    \end{tabularx}
\end{table}

Complementing the downstream training evaluation, we qualitatively
compare scenes generated by Holodeck, EmbodiedGen~V2, SceneSmith,
and our method for two navigation tasks.
We focus this comparison on the three baselines with higher
task usability in Table~\ref{tab:training_utility};
LayoutVLM, which achieves the lowest task usability (26.7\%),
is included in the quantitative evaluation but omitted here.
We check whether each scene contains the required rooms and
target object and whether a robot (0.30\,m in diameter,
0.50\,m tall) can reach along a
collision-free path.

\begin{figure*}[t]
    \centering
    \includegraphics[width=0.8\textwidth]{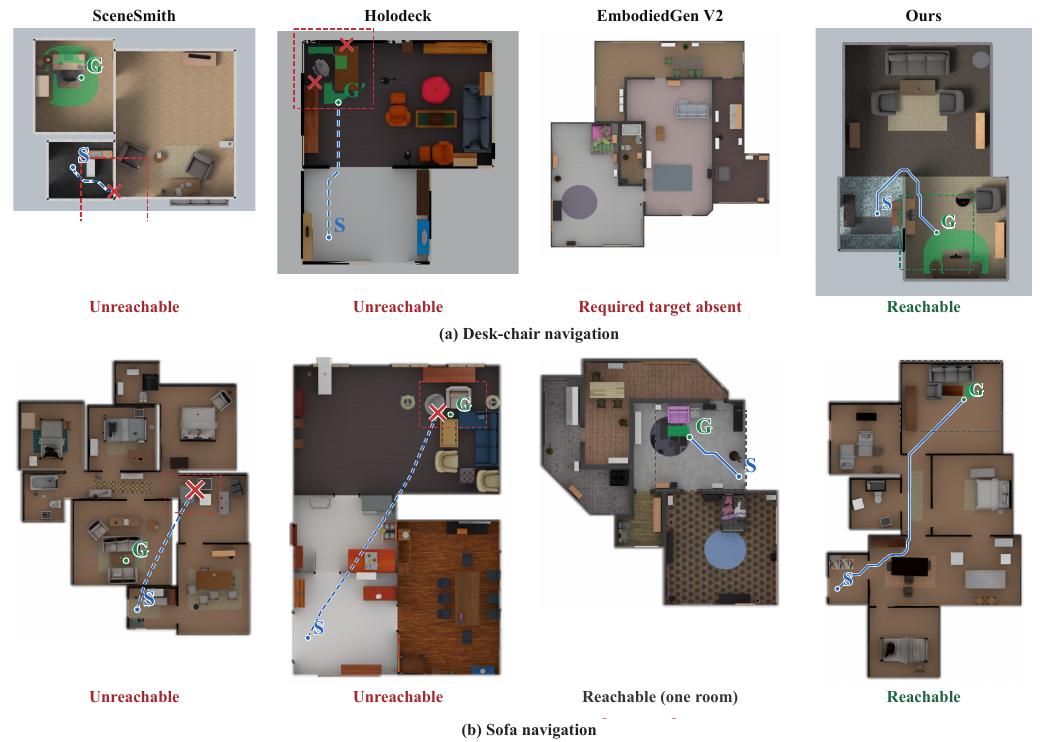}
    \caption{\textbf{Task executability in generated scenes.}
        All methods receive the same task description for each case. \textbf{(a)} The robot starts in the foyer and searches for a desk chair in the home. \textbf{(b)} The robot starts near the home entrance and searches for a sofa in the home. }

\label{fig:task_executability}
\end{figure*}

In Fig.~\ref{fig:task_executability}(a), SceneSmith places
the target in a separate study, but a wall blocks the
foyer exit, preventing navigation from the specified start.
In Holodeck, the target chair is present but its approach
region is inaccessible, whereas EmbodiedGen~V2 omits the
required desk chair.
Our scene contains the required  target chair and provides a collision-free route from the foyer
to a valid target approach position.

In Fig.~\ref{fig:task_executability}(b), an obstructed
passage prevents access to the sofa in SceneSmith,
while furniture placement restricts the target approach
region in Holodeck.
Although the sofa is reachable in EmbodiedGen~V2,
the route remains within a single room 
Our scene provides a 12.85\,m collision-free route through
four regions, allowing the robot to approach the sofa
while introducing a more challenging cross-room navigation
task with potential value for policy training.
Additional qualitative comparisons of generated scenes
are provided in Appendix.
\subsection{Ablation Studies}
\label{Ablation}
We ablate Task-Difficulty-Aware Scene Planning, Execution-Grounded Diagnosis, and Constrained Scene Editing to assess how structured task representations and execution-based feedback contribute to downstream training utility, and how  editing affects generation efficiency.

\noindent\textbf{Task-Difficulty-Aware Scene Planning.}
To assess the role of structured task representations,
we bypass task parsing and task-conditioned scene graph
construction, feeding the original task description directly
to the scene generator.
As shown in Table~\ref{tab:ablation}, this ablation reduces
the downstream policy's aggregate success rate from
79.63\% to 78.15\%, with SPL and SoftSPL decreasing from
0.388 to 0.370 and from 0.400 to 0.382, respectively.
These results support the use of structured intermediate
representations to translate task requirements into generation
instructions, improving the utility of generated scenes for
downstream policy learning.

\noindent\textbf{Execution-Grounded Diagnosis.}
We examine the feedback acceptance criterion by comparing
scenes associated with different paired execution outcomes.
The full method retains scenes where execution fails without
assistance but succeeds with assistance.
Two alternative configurations use scenes where execution
either succeeds or fails under both conditions for policy training.
As shown in Table~\ref{tab:ablation}, the full method achieves
the highest aggregate success rate among these configurations
at 79.63\%, compared with 70.19\% for Both-success and
75.37\% for Both-failure.
It also achieves a higher aggregate SPL of 0.388,
compared with 0.369 and 0.371, respectively.
These results support our feedback acceptance criterion,
suggesting that scenes where assistance resolves execution
failures provide more effective training environments
for downstream policy learning.
Additional ablations on different forms of oracle-assisted
 hints are provided in
Appendix.

\noindent\textbf{Constrained Scene Editing.}
To assess the efficiency of local scene editing, we replace
it with regeneration from scratch.
When a candidate fails to meet the acceptance criterion,
the baseline regenerates the scene from the original prompt,
whereas the full method applies local edits guided by
execution feedback.
Both configurations use the same task description and
paired execution evaluation protocol.
We additionally report the token consumption of
an unmodified SceneSmith run using the same prompt.
Since training scenes are generated offline, we focus
our cost analysis on language-model token consumption
during data generation, rather than end-to-end runtime
or total computational cost.
As shown in Table~\ref{tab:editing_efficiency},
our method consumes 15.65M tokens, compared with
153.10M for SceneSmith and 146.08M for regeneration
from scratch.
This difference is consistent with the task-usability
gap in Fig.~\ref{fig:method_comparison}(a).
For a fixed number of usable training scenes, a lower
usable-scene yield requires more generation attempts
and therefore increases cumulative token consumption.
Our method uses policy feedback to identify and revise
local scene configurations, reusing the remaining scene
instead of repeatedly generating it from scratch.
This reuse reduces repeated generation work and helps
explain the lower token consumption in this case.

\section{Conclusion}
\label{sec:conclusion}
We presented PAGen, a policy-in-the-loop agentic framework
for generating and refining indoor scenes for navigation
policy training.
It integrates task- and difficulty-aware planning,
paired execution diagnosis, and constrained local editing
to select and adapt scenes while preserving task requirements
and scene validity.
Experiments demonstrate improved data efficiency and
navigation performance, lower token consumption than
full-scene regeneration in the evaluated setting, and
further performance gains over successive adaptation
and training rounds.
\textbf{Limitation.} Extending beyond object-goal navigation to sequential-goal
and object-interaction tasks remains future work.

\section*{LLM Usage Statement}

OpenAI Codex was used to assist with manuscript drafting and
editing, consistency checks, and code development and debugging.
Experimental results were obtained from actual runs.
The authors reviewed and verified all AI-assisted content
and take full responsibility for the final paper and code.
{
    \small
    \bibliographystyle{ieeenat_fullname}
    \bibliography{main}
}


\clearpage
\appendix
\section*{Appendix}
\suppressfloats[t]





\section{Additional Implementation Details}
\label{sec:supp_implementation}

\paragraph{Policy optimization.}
We initialize the navigation policy from the
released LongNav-R1 RL checkpoint~\cite{hu2026longnav}.
We optimize the language-model LoRA
parameters~\cite{hu2021lora} while keeping
the pretrained backbone, including the visual
encoder, frozen.
LoRA is applied to the attention projections
(\texttt{q\_proj}, \texttt{k\_proj},
\texttt{v\_proj}, and \texttt{o\_proj})
and feed-forward projections
(\texttt{gate\_proj}, \texttt{up\_proj},
and \texttt{down\_proj}).

Each sampling cycle collects 16 new trajectories
using the current policy.
The newly collected trajectories are optimized
for two epochs, with gradients accumulated over
four trajectories per optimizer update.
This yields eight optimizer updates per cycle.
Advantage estimation uses a rolling history of
at most 256 trajectories.
Training rollouts permit at most 350 actions.
The reference policy is a frozen copy of the
initial policy.
Optimization hyperparameters are summarized
in Table~\ref{tab:additional_training_settings}.

\begin{table}[t]
    \centering
    \caption{
        Optimization settings for the LongNav-R1
        experiments.
    }
    \label{tab:additional_training_settings}
    \footnotesize
    \setlength{\tabcolsep}{4pt}
    \renewcommand{\arraystretch}{1.05}
    \begin{tabular}{lc}
        \toprule
        Parameter & Value \\
        \midrule
        Optimizer & AdamW \\
        Learning rate & $2\times10^{-6}$ \\
        LoRA rank & 128 \\
        LoRA scaling factor & 256 \\
        LoRA dropout & 0 \\
        Effective batch size (trajectories) & 4 \\
        New trajectories per cycle & 16 \\
        Optimization epochs per cycle & 2 \\
        Advantage-history size & 256 \\
        Discount factor & 0.95 \\
        KL coefficient & 0.001 \\
        Entropy coefficient & 0.002 \\
        Maximum gradient norm & 1.0 \\
        Warmup updates & 32 \\
        Learning-rate schedule & Linear \\
        Configured schedule length & 20,000 \\
        \bottomrule
    \end{tabular}
\end{table}

The learning-rate schedule retains its configured
20,000-update horizon; each training round is stopped
after the 128 optimizer updates specified in the
main paper.

\begin{table*}[t]
    \centering
    \caption{
        Navigation performance of \textbf{LongNav-R1} trained on scenes
        generated by different methods, evaluated on the full
        evaluation sets of HM3D V1, HM3D V2, and HSSD.
        Overall metrics are weighted by the respective
        episode counts of 2,000, 1,000, and 1,248.
        SR is reported in percentages and ADL in meters.
        Best results in each column are highlighted in bold.
    }
    \label{tab:full_evaluation}

    \footnotesize
    \setlength{\tabcolsep}{5pt}
    \renewcommand{\arraystretch}{1.1}

    \begin{tabular*}{\textwidth}{
        @{\extracolsep{\fill}}l*{8}{c}@{}
    }
        \toprule
        & \multicolumn{2}{c}{HM3D V1}
        & \multicolumn{2}{c}{HM3D V2}
        & \multicolumn{2}{c}{HSSD}
        & \multicolumn{2}{c}{Overall} \\
        \cmidrule(lr){2-3}
        \cmidrule(lr){4-5}
        \cmidrule(lr){6-7}
        \cmidrule(lr){8-9}

        Scene source
        & SR$\uparrow$ & ADL$\downarrow$
        & SR$\uparrow$ & ADL$\downarrow$
        & SR$\uparrow$ & ADL$\downarrow$
        & SR$\uparrow$ & ADL$\downarrow$ \\
        \midrule

        Holodeck
        & 74.95 & 2.311
        & 80.60 & 1.502
        & 72.11 & 2.236
        & 75.45 & 2.099 \\

        LayoutVLM
        & 69.90 & 2.841
        & 76.60 & 1.733
        & 67.31 & 2.870
        & 70.72 & 2.588 \\

        EmbodiedGen V2
        & 75.60 & 2.672
        & 80.30 & 1.359
        & 74.52 & 2.209
        & 76.39 & 2.227 \\

        SceneSmith
        & 76.75 & 2.514
        & 82.10 & 1.337
        & 77.48 & 1.997
        & 78.22 & 2.085 \\
        \midrule

        PAGen (Ours)
        & \textbf{77.35} & \textbf{1.977}
        & \textbf{89.10} & \textbf{1.106}
        & \textbf{77.96} & \textbf{1.807}
        & \textbf{80.30} & \textbf{1.722} \\

        \bottomrule
    \end{tabular*}
\end{table*}

\paragraph{Evaluation subset construction.}
For each evaluation dataset, we construct a fixed
180-episode subset covering six target categories:
bed, chair, plant, sofa, toilet, and TV.
Each category contributes 30 episodes.
Within each category, eligible episodes are divided
into three equal-frequency bins according to their
initial geodesic distances, with ten episodes
selected from each bin.
Selection additionally preserves scene coverage
and promotes spatial diversity among starting
positions.
The procedure uses a base random seed of 20261103
and excludes technically invalid episodes.
Policy success, SPL, and action outcomes are not
used for subset selection.
The resulting episode sets remain fixed across
methods and training rounds.

\section{Navigation Performance on Full Evaluation Sets}
\label{sec:full_set_evaluation}

\paragraph{Evaluation setup.}
To examine whether the findings from the fixed
evaluation subsets extend to a broader evaluation
scope, we evaluate on the full evaluation sets of
HM3D V1 and HM3D V2~\cite{
ramakrishnan2021habitat,yadav2023habitat},
and HSSD~\cite{khanna2024habitat}.
We evaluate the policies trained in the main
experiments without further parameter updates.
Within each dataset, all policies are tested using
the same scenes, starting states, and goals.
All other evaluation settings remain unchanged
from the main paper.

Table~\ref{tab:full_evaluation} reports success
rate (SR) and average final distance to the target
(ADL) for each dataset.

\paragraph{Results.}
Table~\ref{tab:full_evaluation} shows that PAGen achieves
the highest SR and lowest ADL on all three full
evaluation sets.
Overall, PAGen attains an SR of 80.30\%, exceeding
SceneSmith, the strongest baseline in overall SR,
by 2.08 percentage points, while reducing overall
ADL from 2.085\,m to 1.722\,m.
The magnitude of improvement varies across datasets.
On HM3D V2, PAGen achieves an SR of 89.10\%,
outperforming SceneSmith by 7.00 percentage points.
The SR gains on HM3D V1 and HSSD are smaller,
but PAGen still achieves lower ADL than all baselines.
Thus, policies trained on PAGen scenes complete
more tasks and terminate closer to the target
on average across the evaluated episodes.
The consistent advantages across the three datasets
support the findings from the fixed subsets in
the main paper, indicating that the training
utility of PAGen-generated scenes extends beyond
the selected evaluation subsets.

\section{Generalization Across Navigation Policies}
\label{sec:policy_generalization}

\begin{table*}[t]
    \centering
    \footnotesize
    \setlength{\tabcolsep}{5pt}
    \renewcommand{\arraystretch}{1.1}

    \caption{
        Navigation performance of \textbf{CompassNav} trained on scenes
        generated by different methods.
        Evaluation comprises 180 episodes per dataset,
        totaling 540 episodes across HM3D V1, HM3D V2, and HSSD.
        SR is reported in percentages and ADL in meters.
        Overall is the arithmetic mean across the three datasets.
        Best results in each column are highlighted in bold.
    }
    \label{tab:compassnav_results}

    \begin{tabular*}{\textwidth}{
        @{\extracolsep{\fill}}l*{8}{c}@{}
    }
        \toprule
        & \multicolumn{2}{c}{HM3D V1}
        & \multicolumn{2}{c}{HM3D V2}
        & \multicolumn{2}{c}{HSSD}
        & \multicolumn{2}{c}{Overall} \\
        \cmidrule(lr){2-3}
        \cmidrule(lr){4-5}
        \cmidrule(lr){6-7}
        \cmidrule(lr){8-9}

        Training scene source
        & SR$\uparrow$ & ADL$\downarrow$
        & SR$\uparrow$ & ADL$\downarrow$
        & SR$\uparrow$ & ADL$\downarrow$
        & SR$\uparrow$ & ADL$\downarrow$ \\
        \midrule

        Holodeck
        & 40.00 & 4.373
        & 77.78 & 1.867
        & 55.56 & 1.971
        & 57.78 & 2.737 \\

        LayoutVLM
        & 44.44 & 2.773
        & 75.00 & 2.816
        & 50.00 & 2.183
        & 56.48 & 2.591 \\

        EmbodiedGen V2
        & 39.44 & 3.782
        & 79.44 & 1.805
        & 52.22 & 2.213
        & 57.03 & 2.600 \\

        SceneSmith
        & 43.89 & 3.365
        & 80.00 & 1.667
        & 54.44 & 2.044
        & 59.44 & 2.359 \\
        \midrule

        PAGen(Ours)
        & \textbf{45.56} & \textbf{2.645}
        & \textbf{81.11} & \textbf{0.728}
        & \textbf{58.33} & \textbf{1.526}
        & \textbf{61.67} & \textbf{1.633} \\

        \bottomrule
    \end{tabular*}
    
    \par\vspace{12pt}

    \caption{
        Navigation performance of \textbf{OmniNav} trained on scenes
        generated by different methods.
        Evaluation comprises 180 episodes per dataset,
        totaling 540 episodes across HM3D V1, HM3D V2, and HSSD.
        SR is reported in percentages and ADL in meters.
        Overall is the arithmetic mean across the three datasets.
        Best results in each column are highlighted in bold.
    }
    \label{tab:omninav_results}

    \begin{tabular*}{\textwidth}{
        @{\extracolsep{\fill}}l*{8}{c}@{}
    }
        \toprule
        & \multicolumn{2}{c}{HM3D V1}
        & \multicolumn{2}{c}{HM3D V2}
        & \multicolumn{2}{c}{HSSD}
        & \multicolumn{2}{c}{Overall} \\
        \cmidrule(lr){2-3}
        \cmidrule(lr){4-5}
        \cmidrule(lr){6-7}
        \cmidrule(lr){8-9}

        Training scene source
        & SR$\uparrow$ & ADL$\downarrow$
        & SR$\uparrow$ & ADL$\downarrow$
        & SR$\uparrow$ & ADL$\downarrow$
        & SR$\uparrow$ & ADL$\downarrow$ \\
        \midrule

        Holodeck
        & 45.55 & 5.133
        & 50.00 & 3.155
        & 40.00 & 4.618
        & 45.18 & 4.302 \\

        LayoutVLM
        & 46.67 & 4.690
        & 50.55 & 3.011
        & 49.44 & \textbf{3.974}
        & 48.89 & 3.892 \\

        EmbodiedGen V2
        & 42.77 & 5.525
        & 57.22 & 2.673
        & 43.33 & 4.634
        & 47.77 & 4.277 \\

        SceneSmith
        & 43.33 & 4.981
        & 58.33 & 2.644
        & 40.00 & 4.656
        & 47.22 & 4.094 \\
        \midrule

        PAGen (Ours)
        & \textbf{47.77} & \textbf{4.612}
        & \textbf{60.00} & \textbf{2.449}
        & \textbf{50.55} & 4.355
        & \textbf{52.77} & \textbf{3.805} \\

        \bottomrule
    \end{tabular*}
\end{table*}

\noindent\textbf{Experimental objective.}
We conduct additional experiments with
CompassNav~\cite{li2026compassnav} and
OmniNav~\cite{xue2026omninav} to examine
the applicability of PAGen to different
navigation policies.
For each policy, we construct a corresponding PAGen scene
collection based on its execution feedback and use these
scenes to train the policy, comparing against training
on scenes generated by other methods.
This experiment considers a single round of scene
construction and policy training to assess whether the
training benefits of PAGen extend beyond the navigation
policy used in the main experiments.

\noindent\textbf{Scene construction and comparison setup.}
For CompassNav and OmniNav, we construct policy-specific
PAGen training scene collections using feedback from their
respective initial policies, following the procedure
described in the main paper.
These scenes are then used to fine-tune the corresponding
policy.
Policy parameters remain fixed during scene construction.
We compare training on scenes generated by
Holodeck~\cite{yang2024holodeck},
LayoutVLM~\cite{sun2025layoutvlm},
EmbodiedGen V2~\cite{wang2026embodiedgen},
SceneSmith~\cite{pfaff2026scenesmith},
and PAGen.
For each policy, all comparison runs are independently
initialized from the same released checkpoint, with all
experimental settings held constant except for the
source of training scenes.

\noindent\textbf{CompassNav adaptation.}

We initialize the policy from the released
CompassNav-7B checkpoint and reuse its public
navigation candidate module, input template,
and hybrid reward~\cite{li2026compassnav}.
Training uses group relative policy optimization
(GRPO)~\cite{shao2024deepseekmath}.
We collect navigation training data in the generated scenes,
compute geodesic distances to target viewpoints using the
navigation mesh, and filter anomalous trajectories and
low-quality target images.
For parameter-efficient fine-tuning, we insert LoRA adapters
into the attention and feed-forward projections of all
language-model layers while freezing all original model
parameters.
We use a LoRA rank of 128, a scaling factor of 256,
and zero dropout.
Training uses a learning rate of $10^{-6}$, five sampled
responses per input, a KL regularization coefficient
of 0.01, and 128 optimizer updates.

\noindent\textbf{OmniNav adaptation.}
We initialize the policy from the released OmniNav-relay
checkpoint and use its ActionFormer navigation branch.
Training follows the official supervised fine-tuning
implementation with waypoint, heading, and arrival
prediction objectives.
We construct training samples from continuous navigation
demonstrations collected in the generated scenes,
including historical observations, current three-view
images, and future navigation targets.
We apply LoRA to the attention projections of the language
model and optimize only the adapter parameters, keeping
all remaining model parameters frozen.
The LoRA rank and scaling factor are set to 8 and 16,
respectively, with a dropout rate of 0.05.
We use a learning rate of $10^{-5}$, a cosine learning-rate
schedule, an effective batch size of 2, and a fixed budget
of 1,000 optimizer updates.

\begin{table}[t]
    \centering
    \caption{
        Ablation of oracle-assisted hints on 90 matched
        episodes.
        Oracle semantic location is the default in PAGen.
        Best results among the listed configurations
        are highlighted in bold.
    }
    \label{tab:oracle_hint_ablation}
    \footnotesize
    \setlength{\tabcolsep}{8pt}
    \renewcommand{\arraystretch}{1.08}
    \begin{tabular}{@{}lcc@{}}
        \toprule
        Configuration & SR (\%)$\uparrow$ & SPL$\uparrow$ \\
        \midrule
        Standard (none)
        & 68.88 & 0.4057 \\
        Oracle pose
        & 63.33 & 0.3641 \\
        Oracle map
        & 46.67 & 0.2948 \\
        Oracle goal location
        & 56.66 & 0.3753 \\
        Oracle target visibility
        & 70.00 & \textbf{0.4167} \\
        Oracle semantic location
        & \textbf{74.44} & 0.4075 \\
        \bottomrule
    \end{tabular}
\end{table}

\begin{figure*}[t]
    \centering
    \includegraphics[width=\textwidth]{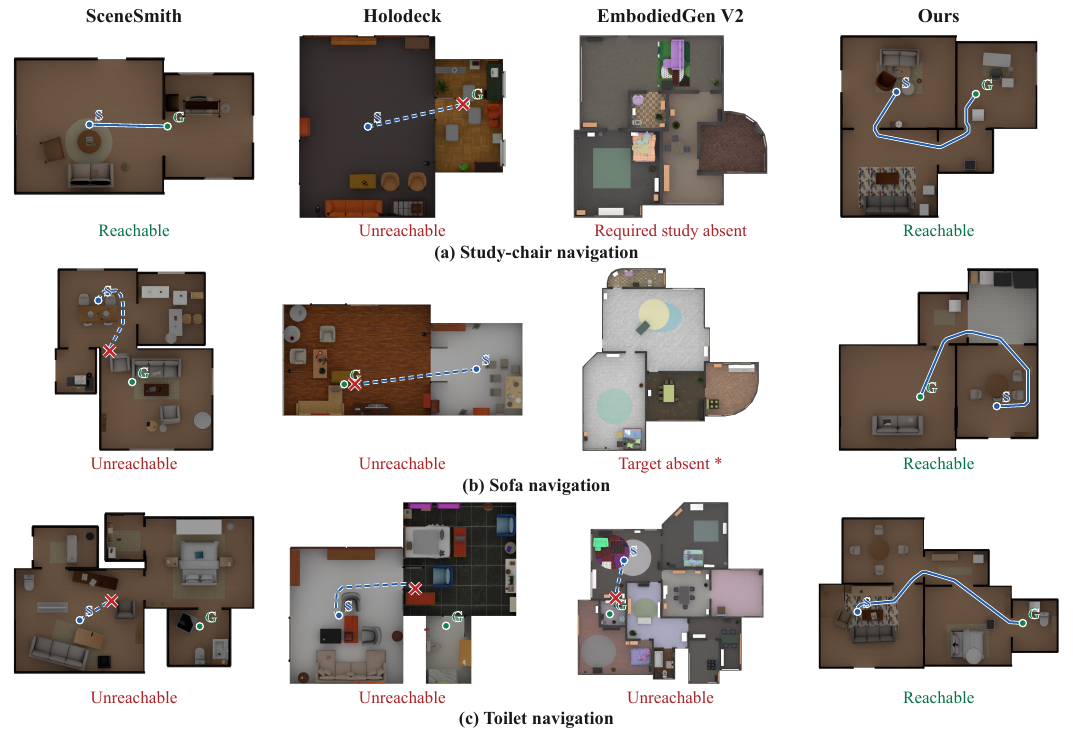}
    \caption{
    \textbf{Additional qualitative results.}
    Each row compares scenes associated with the same
    task description:
    (a) study-chair navigation,
    (b) sofa navigation, and
    (c) toilet navigation.
    S and G denote the start and goal approach
    position, respectively.
    Solid blue lines indicate feasible geometric
    paths; dashed blue lines are schematic
    connections, with red crosses marking verified
    impassable locations.
    Reachability is evaluated using the robot
    dimensions specified in the experimental setup.
    }
    \label{fig:additional_cases}
\end{figure*}

\noindent\textbf{Evaluation protocol.}
We use the same fixed evaluation subsets as in the main
paper, comprising 180 episodes each from HM3D V1, HM3D V2,
and HSSD, for a total of 540 episodes.
Evaluation scenes are separate from the training scenes.
For each policy, all comparison runs use identical
evaluation tasks, initial states, success criteria,
and maximum episode lengths.
No auxiliary information is provided during evaluation.
We report success rate (SR) and average final distance
to the goal (ADL) to quantify the performance changes
associated with each training scene source.
Overall metrics are aggregated over all 540 episodes.

\noindent\textbf{Results.}
In Table~\ref{tab:compassnav_results}, CompassNav trained
on our generated scenes achieves the highest SR and
lowest ADL on all three datasets.
Its overall SR reaches 61.67\%, exceeding SceneSmith,
the strongest baseline overall, by 2.23 percentage points.
Overall ADL decreases from 2.359\,m to 1.633\,m,
a reduction of 0.726\,m.
On HM3D V2, the model achieves an SR of 81.11\%
and reduces ADL from the best baseline result
of 1.667\,m to 0.728\,m.
Both metrics also outperform all baselines
on HM3D V1 and HSSD.

In Table~\ref{tab:omninav_results}, training OmniNav
on PAGen scenes yields the highest SR on all three
datasets, together with the best overall SR and ADL.
PAGen achieves an overall SR of 52.77\%,
approximately 3.9 percentage points above LayoutVLM,
while reducing overall ADL from 3.892\,m to 3.805\,m.
On HM3D V2, PAGen improves SR from the best baseline
result of 58.33\% to 60.00\% and reduces ADL
from 2.644\,m to 2.449\,m.
It also achieves the best results on both metrics
on HM3D V1.
On HSSD, PAGen attains the highest SR,
whereas LayoutVLM achieves the lowest ADL,
indicating that improved task completion does not
necessarily imply a lower average final distance
across all episodes.

Taken together, the CompassNav and OmniNav comparisons
support the training utility of PAGen-generated scenes
across different navigation policies.

\section{Ablation of Oracle-Assisted Hints}
\label{sec:oracle_hint_ablation}

\paragraph{Objective and setup.}
This section supplements Sec.~4.3
with an ablation of different forms of oracle-assisted hints.
We fix the navigation policy parameters and vary only
the auxiliary information provided during execution-grounded
diagnosis to assess its effects on navigation performance
and paired execution outcomes.
The oracle-assisted condition in PAGen uses semantic
location hints, termed \textit{oracle semantic location}
in this section; the remaining configurations serve
as comparisons.

We evaluate the policy on 90 paired
navigation tasks across 15 generated scenes, with six
initial poses per scene.
All conditions share identical scene geometry, targets,
initial poses, policy weights, and random seeds.
Each episode allows at most 500 steps and succeeds
when the policy issues a stop action at a geodesic distance
of less than 1\,m from a valid target viewpoint.
No additional policy training is performed.

\paragraph{Hint configurations.}
We compare standard execution without auxiliary information
against five oracle-assisted configurations.
All configurations use the same navigation policy and
retain the original RGB observations, differing only
in the additional information provided.

\noindent\textit{Oracle pose.}
We obtain the agent's ground-truth 3D position and
orientation from Habitat-Sim~\cite{savva2019habitat}
and provide its world coordinates and heading as text.
The prompt specifies that coordinates are expressed
in meters, the Y-axis is vertical, and heading is measured
from the world negative Z-axis toward the positive X-axis.
Neither the target location nor an environment map
is provided in this condition.

\noindent\textit{Oracle map.}
We extract a complete navigability map at the agent's
current height from the Habitat-Sim navigation mesh
(NavMesh), using a spatial resolution of 0.1\,m,
and render it as an additional $640 \times 640$ image.
The map distinguishes traversable and non-traversable
regions by color and marks the agent's current position
and heading.
The policy receives the map image, a textual legend
and coordinate convention, and the position and heading
information specified in the oracle pose condition.

\noindent\textit{Oracle goal location.}
Using the agent's ground-truth pose and the target
object's ground-truth center, we compute the target's
direction relative to the agent's heading and their
horizontal Euclidean distance.
This information is provided as text, with direction
discretized into eight directional bins.
The prompt explicitly identifies the distance as
a straight-line measurement and clarifies that
the indicated direction does not imply a collision-free
path.

\noindent\textit{Oracle target visibility.}
We determine target visibility from the ground-truth
semantic instance annotations of the current camera view.
The target is considered visible if at least one pixel
belongs to the target instance.
When visible, the centroid of the target pixels determines
its location within a $3 \times 3$ image grid,
such as the middle-left region.
Target visibility and the corresponding image region
are supplied to the policy as text.

\noindent\textit{Oracle semantic location.}
Following the construction described in the main paper,
we provide the target room and, when available,
a nearby reference object satisfying the selection criteria.
This is the default assistance configuration in PAGen,
with reference-object selection following the same rules
as in the main paper.

The five configurations are evaluated independently
rather than cumulatively.
Under all conditions, the policy autonomously selects
all navigation actions, including the stop action.

\paragraph{Evaluation metrics.}
We report success rate (SR) and SPL to measure
task completion and path efficiency, respectively,
under each hint configuration.
All configurations are evaluated on the same
navigation tasks.

\paragraph{Results.}
As shown in Table~\ref{tab:oracle_hint_ablation},
oracle semantic location achieves the highest SR among
the listed configurations, increasing SR from 68.18\%
to 74.24\%.
SPL improves marginally from 0.4057 to 0.4075,
indicating that the observed gains primarily concern
task completion.
Oracle target visibility achieves the highest SPL,
with a smaller improvement in SR.
In contrast, oracle pose, map, and goal location yield
lower SR than standard execution.
These results suggest that additional ground-truth
information alone does not ensure improved navigation
performance; its utility also depends on the compatibility
of its content and representation with the policy.
The improvement obtained with oracle semantic location
therefore provides empirical support for the assistance
configuration adopted in PAGen's paired execution diagnosis.

\section{Additional Qualitative Results}
\label{sec:additional_qualitative_results}

Figure~\ref{fig:additional_cases} presents additional
qualitative comparisons across three navigation tasks:
finding a study chair, a sofa, and a toilet.
Each row corresponds to one task, while the columns
show scenes associated with different methods.
The visualizations highlight room layouts, target
availability, and the spatial relationships between
the start and goal approach positions.

These examples illustrate differences in target
availability and spatial accessibility.
In Fig.~\ref{fig:additional_cases}(a), both SceneSmith
and our method provide feasible paths to the target
chair, whereas the Holodeck scene exhibits an
obstructed approach and the EmbodiedGen~V2 scene
lacks the required separate study.
Figure~\ref{fig:additional_cases}(b) illustrates
obstructed access to the sofa or the absence of
the target sofa.
In Fig.~\ref{fig:additional_cases}(c), the target
toilet is present in all three baseline scenes,
but impassable locations prevent access from
the start to the goal approach region.
The illustrated scenes from our method contain
the corresponding targets and provide feasible
paths to valid goal approach positions.



\end{document}